\documentclass{article}

\usepackage{microtype}
\usepackage{graphicx}
\usepackage{subcaption}
\usepackage{booktabs}
\usepackage{multirow}
\usepackage{amsmath,amssymb,amsthm}
\usepackage{mathtools}
\usepackage{placeins}
\usepackage{hyperref}

\usepackage[preprint]{icml2026}
\theoremstyle{plain}
\newtheorem{theorem}{Theorem}

\newtheorem{assumption}{Assumption}
\theoremstyle{definition}
\newtheorem{definition}{Definition}

\icmltitlerunning{Why Reconstruction Hurts Driving: Minimal Sufficient World-Action Models}

\begin{document}

\twocolumn[
\icmltitle{Why Reconstruction Hurts Driving: Minimal Sufficient World-Action Models via Action-Sensitive Bisimulation Flow Matching}

\icmlsetsymbol{equal}{*}

\begin{icmlauthorlist}
\icmlauthor{Jianxun Cui}{hit_trans,hit_cq}
\icmlauthor{Ping Wu}{changan}
\icmlauthor{Tianhao Yang}{hit_comp,hit_cq}
\icmlauthor{Xiaoji Zhou}{caeri}
\icmlauthor{Shen Zhang}{hit_trans,hit_cq}
\icmlauthor{Jiabao Zhang}{hit_comp,hit_cq}
\end{icmlauthorlist}

\icmlaffiliation{hit_trans}{School of Transportation Science and Engineering, Harbin Institute of Technology, Harbin, China}
\icmlaffiliation{hit_cq}{Chongqing Research Institute of HIT, Chongqing, China}
\icmlaffiliation{changan}{Chongqing Changan Automobile Co., Ltd., Chongqing, China}
\icmlaffiliation{hit_comp}{Faculty of Computing, Harbin Institute of Technology, Harbin, China}
\icmlaffiliation{caeri}{China Automotive Engineering Research Institute Co., Ltd., Chongqing, China}

\icmlcorrespondingauthor{Jianxun Cui}{cuijianxun@hit.edu.cn}

\icmlkeywords{World Models, Autonomous Driving, Bisimulation Metrics, Flow Matching, Representation Learning}

\vskip 0.3in
]

\printAffiliationsAndNotice{}

\begin{abstract}
World-Action Models (WAMs) unify predictive world modeling with closed-loop policy generation for autonomous driving, yet prevailing pixel-level and unconstrained latent reconstruction objectives suffer from a severe objective mismatch in complex urban scenes.
We propose MinSu-WAM, a decoder-free Minimal Sufficient World-Action Model replacing generative observation reconstruction with Action-Sensitive Bisimulation Metric (ASBM) contraction, deterministic information bottleneck regularization, live decoupled residual rectified-flow latent dynamics, and zero-initialized residual world guidance.
Modeling driving as an Exogenous-Endogenous Block MDP, we prove that observation reconstruction induces exogenous mutual information that strictly inflates Conditional Flow Matching (CFM) action velocity variance (Theorem~\ref{thm:variance_inflation}), whereas an ASBM-contracted latent flow WAM admits a closed-loop suboptimality bound independent of exogenous dimension and entropy (Theorem~\ref{thm:suboptimality}).
Auditing 850 real-world Occ3D-nuScenes scenes shows that 73.8\% of temporal 3D dynamics stem from exogenous background; across fair real-world probing and 3,000 five-seed closed-loop MetaDrive evaluations, MinSu-WAM cuts CFM velocity variance by $2.29\times$ and outperforms all four competing WAM paradigms by $+4.9\%$ to $+9.5\%$ route completion ($p \le 5.4\times 10^{-4}$) at 322~Hz.
By substituting generative observation fidelity with provably exogenous-invariant, control-sufficient latent geometry, this work establishes a principled foundation for safe, lightweight, and shift-resilient driving world models.
\end{abstract}

\section{Introduction}
\label{sec:intro}

Autonomous driving is a high-dimensional, safety-critical sequential decision problem in which an embodied agent must anticipate surrounding traffic evolution while executing smooth, collision-free control.
World Models and World-Action Models (WAMs)~\citep{hu2023gaia1,wang2024drivedreamer,hafner2023mastering} bridge perception, future imagination, and planning within a unified predictive framework.
While early driving world models focused on pixel-level multi-view video synthesis~\citep{hu2023gaia1,wang2024drivedreamer}, recent approaches have moved toward latent-space or condition-space world representations~\citep{wog2026icml,agentworld2026neurips,worldrft2025arxiv} to avoid the heavy computational burden of dense image generation.

Despite this architectural trend, a central theoretical and empirical question remains open: why do world models with lower future reconstruction error frequently exhibit worse closed-loop driving safety, and what characterizes a minimally sufficient latent state for continuous, safety-critical control?
In real urban driving, sensory observations $o_t$ are dominated by exogenous visual and geometric dynamics---building facades, swaying foliage, terrain, and lighting shifts---that carry high Shannon entropy yet zero causal influence on ego safety or optimal control.
Whenever a world model optimizes pixel reconstruction or unconstrained latent prediction, it allocates representational capacity and gradient energy to these high-entropy exogenous signals~\citep{lambert2020objective}.
Under distribution shifts such as unfamiliar urban textures or dynamic lighting clutter, exogenous perturbations leak into the latent state $z_t$ and corrupt downstream action generation, causing compounding closed-loop failures.

\begin{figure*}[t]
    \centering
    \includegraphics[width=\textwidth]{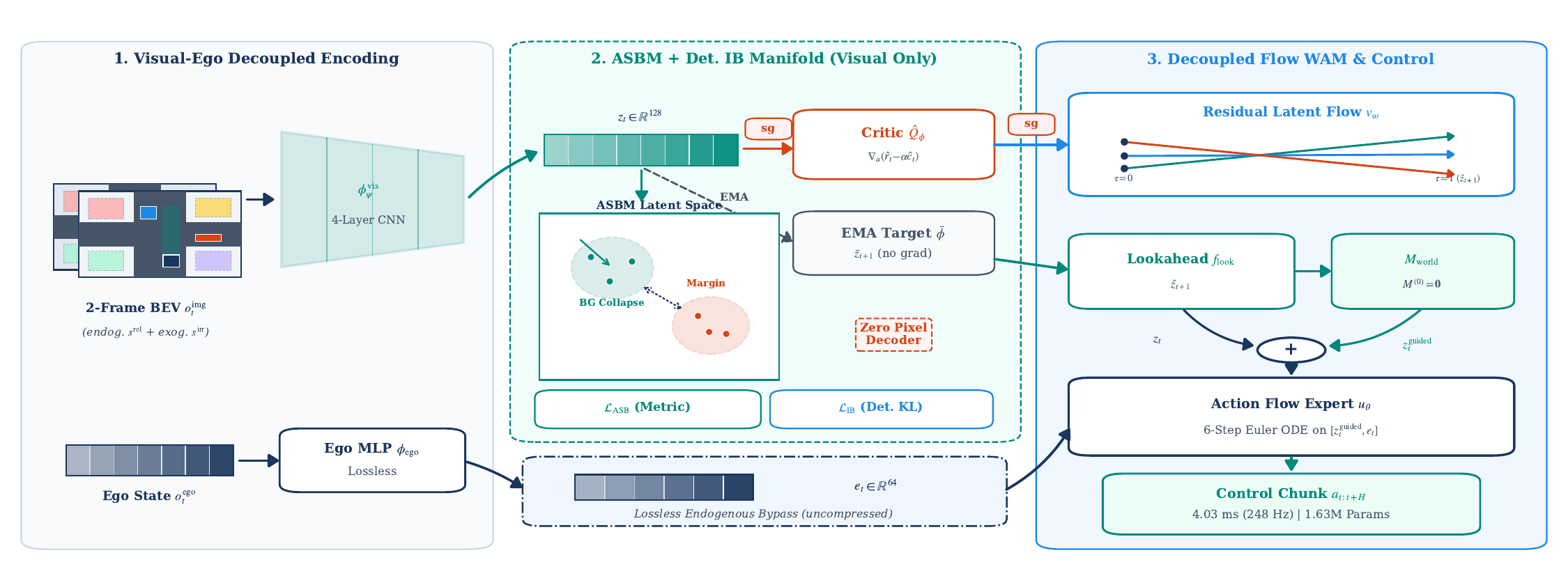}
    \caption{Architecture of MinSu-WAM. (1) High-entropy 2-frame BEV imagery $o_t^{\mathrm{img}}$ is decoupled from noiseless ego kinematics $o_t^{\mathrm{ego}}$ via a lossless endogenous bypass $e_t$. (2) Smooth-L1 Action-Sensitive Bisimulation Metric (ASBM) contraction and a deterministic information bottleneck act strictly on the visual latent $z_t$, annihilating exogenous clutter while sharpening safety-critical boundaries through action-value sensitivity $g_t = \nabla_a(\hat{r}_t - \alpha \hat{c}_t)$. (3) A live decoupled residual rectified-flow dynamics model $v_\omega$ (trained on $\mathrm{sg}(z_t)$ and executed via 2-step Euler ODE) and zero-initialized residual world guidance $M_{\mathrm{world}}$ condition a 6-step Euler ODE action chunk expert $u_\theta$ operating at 322~Hz.}
    \label{fig:arch}
\end{figure*}

We provide a diagnosis, formal theory, and lightweight algorithmic resolution to this objective mismatch (Figure~\ref{fig:arch}). Our contributions are fourfold:
\begin{enumerate}
    \item \textbf{Real-world and closed-loop diagnosis (Section~\ref{sec:diag}).} Auditing all 850 real-world 3D semantic occupancy scenes (5,100 frames, 4,250 temporal pairs) in Occ3D-nuScenes~\citep{tian2023occ3d}, we show that 73.8\% of temporal 3D voxel change energy and 63.4\% of non-free semantic entropy arise from exogenous background, whereas dynamic traffic agents occupy only 5.5\% of visible voxels and 8.5\% of temporal transitions. In closed-loop MetaDrive driving~\citep{li2022metadrive}, sweeping pixel-reconstruction weight $\lambda_{\mathrm{rec}}$ reduces validation pixel MSE by $18.4\times$ while degrading closed-loop route completion by up to 11.3 percentage points.
    \item \textbf{Theoretical guarantees (Section~\ref{sec:theory}).} Modeling driving as an Exogenous-Endogenous Block MDP, we define the Action-Sensitive Bisimulation Metric (ASBM) incorporating safety cost and action-value gradient sensitivity ($\|\nabla_a Q^*\|_2$). We prove that reconstruction strictly inflates Conditional Flow Matching (CFM) action velocity variance (Theorem~\ref{thm:variance_inflation}), whereas an ASBM-contracted latent flow WAM achieves a closed-loop suboptimality bound independent of exogenous background dimension and entropy (Theorem~\ref{thm:suboptimality}).
    \item \textbf{MinSu-WAM architecture (Section~\ref{sec:method}).} We introduce a 1.56M-parameter decoder-free WAM uniting visual-ego decoupling, smooth-L1 ASBM contraction, deterministic information bottleneck regularization, live 2-step decoupled residual rectified-flow latent dynamics, and zero-initialized residual world guidance.
    \item \textbf{Empirical validation (Section~\ref{sec:exp}).} Across fair Occ3D-nuScenes real-world probing, 3,000 five-seed closed-loop MetaDrive evaluations spanning four exogenous shift levels (L0--L3) with paired Wilcoxon tests, and direct five-seed verification of Theorem~\ref{thm:variance_inflation}, MinSu-WAM significantly outperforms every competing WAM paradigm across all shift levels ($+4.9\%$ to $+9.5\%$ RC, all $p \le 5.4\times 10^{-4}$) while running at 322~Hz.
\end{enumerate}

\section{Diagnostic Study: Reconstruction vs.\ Planning}
\label{sec:diag}

We first quantify how generative reconstruction objectives misallocate capacity in real-world 3D driving data and closed-loop control.

\subsection{Real-World 3D Capacity Audit on Occ3D-nuScenes}
\label{sec:occ3d_audit}

We audit all 850 real-world scenes (5,100 sampled frames, 4,250 temporal pairs) of Occ3D-nuScenes~\citep{tian2023occ3d}, partitioning the 17 non-free semantic classes into safety-critical foreground (dynamic agents: \texttt{car}, \texttt{truck}, \texttt{bus}, \texttt{pedestrian}, \texttt{bicycle}, \texttt{motorcycle}, \texttt{trailer}, \texttt{construction\_vehicle}; static obstacles: \texttt{barrier}, \texttt{traffic\_cone}; and \texttt{driveable\_surface}) versus exogenous background (\texttt{manmade}, \texttt{vegetation}, \texttt{terrain}, \texttt{sidewalk}, \texttt{other\_flat}, \texttt{others}).

\begin{table}[t]
\centering
\caption{Real-world 3D capacity audit on Occ3D-nuScenes (850 scenes, 5,100 frames). Exogenous background dominates non-free geometry, entropy, and temporal dynamics.}
\label{tab:occ3d_audit}
\footnotesize
\setlength{\tabcolsep}{4pt}
\begin{tabular}{@{}lccc@{}}
\toprule
Metric (Non-Free Voxels) & Dyn.\ Agents & All FG & Exog.\ BG \\
\midrule
All Voxels Share (\%) & 7.27 & 30.32 & \textbf{69.68} \\
Camera-Visible Share (\%) & 5.53 & 37.96 & \textbf{62.04} \\
Shannon Entropy Share (\%) & --- & 36.63 & \textbf{63.37} \\
Temporal Change Energy (\%) & 8.48 & 26.20 & \textbf{73.80} \\
\bottomrule
\end{tabular}
\end{table}

\begin{figure*}[t]
    \centering
    \includegraphics[width=\textwidth]{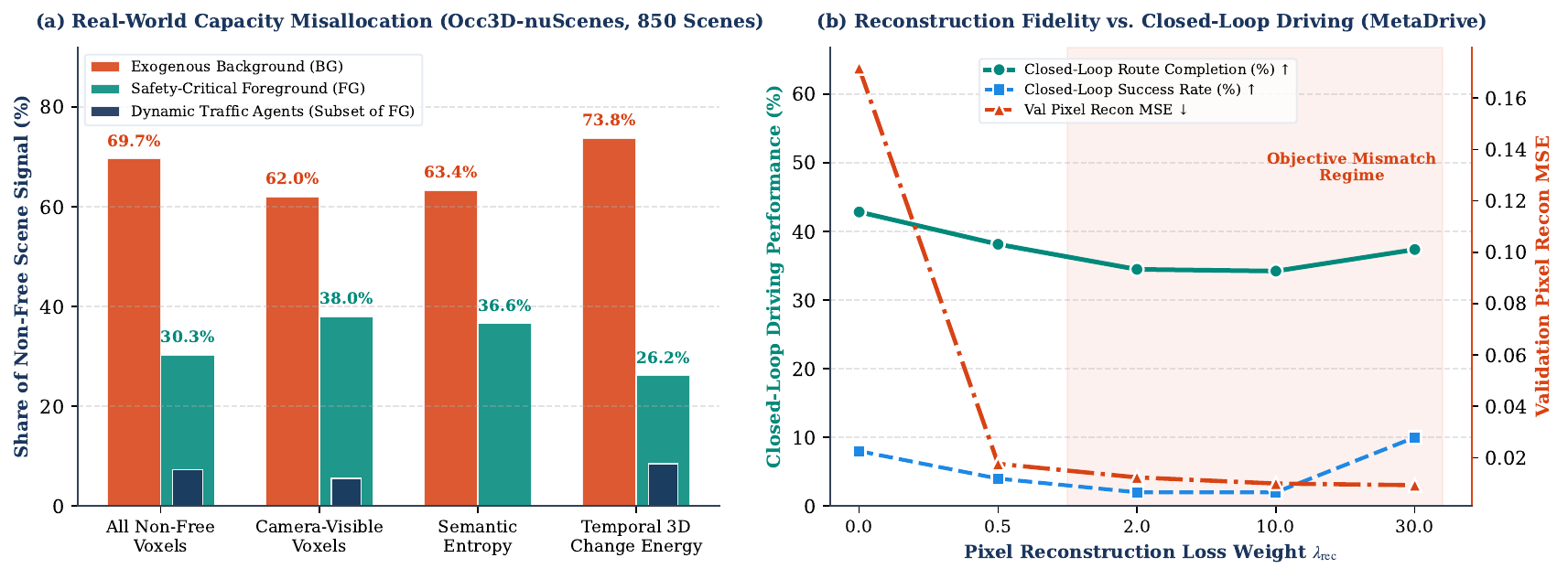}
    \caption{Empirical diagnosis of the reconstruction--planning mismatch. (a) Full audit of 850 real-world Occ3D-nuScenes scenes shows 73.8\% of temporal 3D change energy originates from exogenous background versus 8.5\% from dynamic traffic agents. (b) Sweeping pixel reconstruction weight $\lambda_{\mathrm{rec}}$ on MetaDrive monotonically cuts validation pixel MSE by $18.4\times$ ($0.1717 \to 0.0093$) while degrading closed-loop route completion and success rate under background clutter.}
    \label{fig:diag}
\end{figure*}

Table~\ref{tab:occ3d_audit} and Figure~\ref{fig:diag}(a) reveal a stark asymmetry: 69.68\% of non-free voxels and 73.80\% of frame-to-frame 3D temporal change energy originate solely from exogenous background classes (led by \texttt{vegetation} at 28.75\% and \texttt{manmade} structures at 25.89\%), whereas dynamic traffic agents represent only 5.53\% of camera-visible voxels and 8.48\% of temporal transitions. Any unweighted voxel or pixel reconstruction loss therefore spends nearly three-quarters of its temporal learning signal modeling driving-irrelevant background dynamics.

\subsection{Closed-Loop Reconstruction Weight Sweep}
\label{sec:diag_sweep}

To test whether lower reconstruction error improves closed-loop control, we train a pixel-reconstruction WAM (\texttt{Pixel-WAM}) on MetaDrive while sweeping $\lambda_{\mathrm{rec}} \in \{0.0, 0.5, 2.0, 10.0, 30.0\}$ and evaluating closed-loop across static (L1) and dynamic (L2) urban clutter.
As shown in Figure~\ref{fig:diag}(b), increasing $\lambda_{\mathrm{rec}}$ monotonically reduces validation pixel MSE by $18.4\times$ ($0.17167 \to 0.00933$) and slightly lowers open-loop validation action MSE ($0.0115 \to 0.0108$). In closed-loop execution, however, L1 route completion drops from 42.4\% ($\lambda_{\mathrm{rec}}=0$) to 31.1\%--33.0\% ($\lambda_{\mathrm{rec}} \in [2.0, 30.0]$), and L2 success rate falls from 8.0\% to 0.0\% at $\lambda_{\mathrm{rec}}=10.0$. Reconstruction fidelity and closed-loop driving optimality are thus misaligned.

\section{Theoretical Analysis}
\label{sec:theory}

We formalize autonomous driving world modeling as an Exogenous-Endogenous Block MDP (EE-BMDP) $\mathcal{M} = (\mathcal{S}^{\mathrm{rel}}, \mathcal{S}^{\mathrm{irr}}, \mathcal{O}, \mathcal{A}, P^{\mathrm{rel}}, P^{\mathrm{irr}}, \mathcal{E}, r, c, \gamma)$, where state $s_t = (s_t^{\mathrm{rel}}, s_t^{\mathrm{irr}})$ splits into control-relevant endogenous state $s_t^{\mathrm{rel}}$ and control-irrelevant exogenous state $s_t^{\mathrm{irr}}$, observation $o_t \sim \mathcal{E}(\cdot \mid s_t^{\mathrm{rel}}, s_t^{\mathrm{irr}})$ is emitted injectively, transitions factorize as $P^{\mathrm{rel}}(s_{t+1}^{\mathrm{rel}} \mid s_t^{\mathrm{rel}}, a_t)\, P^{\mathrm{irr}}(s_{t+1}^{\mathrm{irr}} \mid s_t^{\mathrm{irr}})$, and both reward $r$ and safety cost $c$ depend exclusively on $(s_t^{\mathrm{rel}}, a_t)$. Full notation is summarized in Appendix~\ref{app:notation}.

\begin{definition}[Action-Sensitive Bisimulation Metric]
\label{def:asbm}
For safety-cost weight $\alpha \ge 0$, action-sensitivity weight $\eta \ge 0$, and discount factor $\gamma \in (0, 1)$, the Action-Sensitive Bisimulation Metric (ASBM) $d_{\mathrm{ASB}} : \mathcal{O} \times \mathcal{O} \to \mathbb{R}_{\ge 0}$ is the unique fixed point of the $\gamma$-contractive operator
\begin{align}
    d_{\mathrm{ASB}}(o_i, o_j) &= (1-\gamma)\,\mathbb{E}_{a \sim \pi^*}\!\Big[|r(o_i,a)-r(o_j,a)| \nonumber \\
    &\quad + \alpha |c(o_i,a)-c(o_j,a)| \nonumber \\
    &\quad + \eta \|\nabla_a Q^*(o_i,a)-\nabla_a Q^*(o_j,a)\|_2\Big] \nonumber \\
    &\quad + \gamma\,\mathbb{E}_{a \sim \pi^*}\!\Big[W_1\big(P_i, P_j; d_{\mathrm{ASB}}\big)\Big],
    \label{eq:asbm}
\end{align}
where $P_i \triangleq P(\cdot \mid o_i, a)$, $W_1(\cdot, \cdot; d_{\mathrm{ASB}})$ is the 1-Wasserstein distance under $d_{\mathrm{ASB}}$, and $Q^*$ is the optimal safety-augmented action-value function.
\end{definition}

Unlike classical scalar-reward bisimulation~\citep{ferns2004metrics,zhang2021learning}, the safety-cost term $\alpha |c_i - c_j|$ and action-gradient sensitivity $\eta \|\nabla_a Q_i^* - \nabla_a Q_j^*\|_2$ preserve latent resolution near safety-critical boundaries (e.g., tight merges or imminent rear-end conflicts), where small control perturbations induce steep value drops.

\begin{theorem}[Exogenous Variance Inflation]
\label{thm:variance_inflation}
Suppose $\mathcal{E}(s^{\mathrm{rel}}, \cdot)$ is $L_{\mathcal{E}}^{-1}$-expansive on $\mathcal{S}^{\mathrm{irr}}$ with $s^{\mathrm{irr}} \perp s^{\mathrm{rel}}$, and an encoder $\phi$ achieves observation reconstruction MSE $\mathcal{L}_{\mathrm{rec}} \le \delta_{\mathrm{rec}}^2$ with $d_{\mathrm{irr}} = \dim(\mathcal{S}^{\mathrm{irr}})$. Then $z = \phi(o)$ retains exogenous mutual information
\begin{equation}
    I(z; s^{\mathrm{irr}} \mid s^{\mathrm{rel}}) \ge h(s^{\mathrm{irr}}) - \frac{d_{\mathrm{irr}}}{2}\log\!\left(\frac{2\pi e L_{\mathcal{E}}^2 \delta_{\mathrm{rec}}^2}{d_{\mathrm{irr}}}\right),
\end{equation}
which grows strictly positive as $\delta_{\mathrm{rec}} \to 0$. Moreover, for a linear-head (or finite-rank RKHS) Conditional Flow Matching (CFM) velocity estimator $\hat{u}_\theta(a^{(\tau)}, \tau \mid z)$ fitted on $N$ expert transitions with intrinsic action variance $\sigma_{\mathrm{act}}^2$ and exogenous feature rank $d_{\mathrm{eff}}^{\mathrm{irr}} \ge 1$, the expected excess CFM risk over the minimally sufficient velocity field $u^{\mathrm{rel}}$ satisfies
\begin{equation}
    \mathcal{R}_{\mathrm{CFM}}(\hat{u}_\theta) - \mathcal{R}_{\mathrm{CFM}}(u^{\mathrm{rel}}) \ge \frac{\sigma_{\mathrm{act}}^2}{N}\, d_{\mathrm{eff}}^{\mathrm{irr}}\, \kappa_{\mathrm{shift}},
\end{equation}
where $\kappa_{\mathrm{shift}} \triangleq \lambda_{\min}\!\big((\Sigma_{\mathrm{tr}}^{\mathrm{irr}})^{-1}\Sigma_{\mathrm{te}}^{\mathrm{irr}}\big)$ is the exogenous covariance-shift factor ($\kappa_{\mathrm{shift}} = 1$ in-distribution and $\kappa_{\mathrm{shift}} > 1$ under OOD background variance expansion).
\end{theorem}

\begin{theorem}[Exogenous-Invariant Suboptimality Bound]
\label{thm:suboptimality}
Under Assumption~\ref{assump:regularity}, $d_{\mathrm{ASB}}$ is the unique fixed point of a $\gamma$-contraction and satisfies $d_{\mathrm{ASB}}(o_i, o_j)=0$ whenever $s_i^{\mathrm{rel}}=s_j^{\mathrm{rel}}$. If an encoder $\phi$ achieves $\epsilon_{\mathrm{bisim}}$-approximate ASBM embedding, a latent rectified-flow lookahead model achieves 1-Wasserstein transition error $\epsilon_{\mathrm{dyn}}$, and a world-guided flow-matching policy $\pi_\theta$ achieves velocity-field error $\epsilon_{\mathrm{act}}$, then closed-loop safety-augmented value suboptimality satisfies
\begin{equation}
    V^*(o_0) - V^{\pi_\theta}(o_0) \le \frac{2\epsilon_{\mathrm{bisim}}}{(1-\gamma)^2} + \frac{L_Q L_\pi \epsilon_{\mathrm{dyn}}}{1-\gamma} + \frac{L_Q e^{L_u} \epsilon_{\mathrm{act}}}{1-\gamma},
\end{equation}
which is strictly independent of both $\dim(\mathcal{S}^{\mathrm{irr}})$ and $h(s^{\mathrm{irr}})$.
\end{theorem}

Complete, self-contained proofs of Theorems~\ref{thm:variance_inflation} and~\ref{thm:suboptimality} are given in Appendix~\ref{app:proofs}.

\section{Method: MinSu-WAM}
\label{sec:method}

Guided by Theorems~\ref{thm:variance_inflation} and~\ref{thm:suboptimality}, MinSu-WAM removes pixel decoding entirely and learns a minimal sufficient latent world-action model via three coupled components (Figure~\ref{fig:arch}).

\subsection{Visual-Ego Decoupling and Smooth-L1 ASBM}

Low-dimensional ego kinematics and navigation commands $o_t^{\mathrm{ego}} \in \mathbb{R}^{19}$ are noiseless endogenous states and should not be compressed by visual bottlenecks. We decouple the 2-frame BEV visual encoder $\phi_\psi^{\mathrm{vis}}(o_t^{\mathrm{img}}) \to z_t \in \mathbb{R}^{d}$ ($d=128$) from a lossless ego embedding $e_t = \phi_{\mathrm{ego}}(o_t^{\mathrm{ego}}) \in \mathbb{R}^{64}$, applying all bisimulation and information bottleneck objectives exclusively to $z_t$.

To estimate action sensitivity without value iteration, an auxiliary critic head $\hat{Q}_\phi(\mathrm{sg}(z_t), a_t) \to (\hat{r}_t, \hat{c}_t)$ yields analytical sensitivity $g_t = \nabla_{a_t}(\hat{r}_t - \alpha \hat{c}_t)$, where $\mathrm{sg}(\cdot)$ denotes stop-gradient.
For randomly permuted batch pairs $(i, j)$, we enforce smooth-L1 ASBM contraction:
\begin{equation}
    \mathcal{L}_{\mathrm{ASB}} = \mathbb{E}_{i,j}\!\Big[\big(\mathrm{SmoothL1}(z_i, z_j) - d_{\mathrm{ASB}}^{\mathrm{tgt}}(i,j)\big)^2\Big],
\end{equation}
where the stop-gradient target distance is
\begin{align}
    d_{\mathrm{ASB}}^{\mathrm{tgt}}(i,j) &= \mathrm{sg}\Big(|r_i - r_j| + \alpha|c_i - c_j| \nonumber \\
    &\qquad + \eta\|g_i - g_j\|_2 + \gamma W_2(\hat{P}_i, \hat{P}_j)\Big),
\end{align}
and $W_2(\hat{P}_i, \hat{P}_j)$ is the closed-form 2-Wasserstein distance between diagonal Gaussian one-step latent dynamics predictions.

\paragraph{Deterministic Information Bottleneck.}
Standard variational bottlenecks (\texttt{VIB-WAM}) inject reparameterization noise $z_t = \mu_t + \sigma_t \odot \boldsymbol{\xi}$ during training while evaluating deterministically at $\mu_t$, creating a substantial closed-loop train-test mismatch. MinSu-WAM instead adopts a deterministic fixed-variance Gaussian KL bottleneck $\mathcal{L}_{\mathrm{IB}} = \frac{1}{2}\mathbb{E}[\|z_t\|_2^2 / d]$, suppressing exogenous channels with zero sampling mismatch.

\paragraph{Practical Relaxation.}
Following~\citet{zhang2021learning}, we replace intractable exact $W_1$ with closed-form Gaussian $W_2$ and smooth-L1 pairwise distance for gradient stability, and approximate $\nabla_a Q^*$ with the one-step auxiliary critic gradient $g_t = \nabla_a(\hat{r}_t - \alpha\hat{c}_t)$ on offline expert transitions.

\subsection{Decoupled Residual Latent Flow and World Guidance}

To model multi-modal traffic evolution on the ASBM manifold without leaking noisy flow-matching gradients into $\phi_\psi^{\mathrm{vis}}$, we train a decoupled residual rectified-flow dynamics model $v_\omega(\Delta z^{(\tau)}, \tau \mid \mathrm{sg}(z_t))$ targeting $\Delta z_{\mathrm{tgt}} = \bar{z}_{t+1} - \mathrm{sg}(z_t)$, where $\bar{z}_{t+1}$ is produced by an exponential moving average (EMA) target encoder $\bar{\phi}_{\bar{\psi}}$, $\tau \sim \mathcal{U}(0,1)$ is flow interpolation time, and $\boldsymbol{\xi}_z \sim \mathcal{N}(\mathbf{0}, \mathbf{I})$ with scale $\sigma_0 = 0.25$:
\begin{align}
    \mathcal{L}_{\mathrm{dyn\text{-}FM}} &= \mathbb{E}_{\tau,\, \boldsymbol{\xi}_z}\!\Big[\big\|v_\omega\big(\Delta z^{(\tau)}, \tau \mid \mathrm{sg}(z_t)\big) \nonumber \\
    &\qquad\quad - (\Delta z_{\mathrm{tgt}} - \sigma_0 \boldsymbol{\xi}_z)\big\|_2^2\Big],
\end{align}
with $\Delta z^{(\tau)} = (1-\tau)\sigma_0 \boldsymbol{\xi}_z + \tau \Delta z_{\mathrm{tgt}}$.
Crucially, $v_\omega$ is executed live during both training and closed-loop inference via a fast 2-step Euler ODE rollout $\hat{z}_{t+1} = z_t + \mathrm{ODESolve}_2(v_\omega, \mathrm{sg}(z_t))$ to generate future latent lookahead without future action leakage.
We fuse future context into $z_t$ via a zero-initialized residual world projection $M_{\mathrm{world}} \in \mathbb{R}^{d \times d}$ (shared identically across all world-model baselines for strict architectural fairness):
\begin{equation}
    z_t^{\mathrm{guided}} = z_t + M_{\mathrm{world}}\,\hat{z}_{t+1}, \qquad M_{\mathrm{world}}^{(0)} = \mathbf{0},
\end{equation}
feeding $h_t = [z_t^{\mathrm{guided}}, e_t] \in \mathbb{R}^{192}$ into a Conditional Flow Matching action chunk expert $u_\theta(a_{t:t+H}^{(\tau)}, \tau \mid h_t)$ ($H=4$):
\begin{align}
    \mathcal{L}_{\mathrm{act\text{-}FM}} &= \mathbb{E}_{\tau,\, \boldsymbol{\xi}_a}\!\Big[\big\|u_\theta\big(a_{t:t+H}^{(\tau)}, \tau \mid h_t\big) \nonumber \\
    &\qquad\quad - (a_{t:t+H} - \sigma_0 \boldsymbol{\xi}_a)\big\|_{\Lambda_a}^2\Big],
\end{align}
where $\Lambda_a$ is a diagonal weighting matrix balancing steering precision and immediate receding-horizon execution. Six Euler ODE steps initialized at the prior mean $\mathbf{0}$ generate smooth, deterministic controls in real time. The total training objective is
\begin{align}
    \mathcal{L}_{\mathrm{total}} &= \mathcal{L}_{\mathrm{act\text{-}FM}} + \lambda_{\mathrm{bisim}}\mathcal{L}_{\mathrm{ASB}} + \beta\mathcal{L}_{\mathrm{IB}} + 0.2\mathcal{L}_Q \nonumber \\
    &\quad + \lambda_{\mathrm{dyn}}\big(\mathcal{L}_{\mathrm{dyn\text{-}FM}} + 0.5\mathcal{L}_{\mathrm{gauss}}\big),
\end{align}
where $\mathcal{L}_{\mathrm{gauss}}$ and $\mathcal{L}_Q$ supervise the auxiliary Gaussian dynamics head (for closed-form $W_2$) and critic head, respectively.

\section{Experiments}
\label{sec:exp}

We evaluate MinSu-WAM across real-world Occ3D-nuScenes representation probing and multi-seed closed-loop MetaDrive driving under controlled exogenous distractors.

\begin{table*}[t]
\centering
\caption{Fair real-world Occ3D-nuScenes representation probing (3 seeds, strictly equal $1.0\times$ foreground supervision, mean $\pm$ std). Under OOD background permutation across unseen real scenes, MinSu-WM cuts foreground degradation by $5.6\times$ and concentrates 63.44\% of input gradient energy on safety-critical foreground.}
\label{tab:occ3d_probing}
\small
\resizebox{\textwidth}{!}{%
\begin{tabular}{@{}lcccccc@{}}
\toprule
Method & FG mIoU (Clean) $\uparrow$ & FG mIoU (OOD-BG) $\uparrow$ & OOD Drop $\downarrow$ & BG Leak IoU $\downarrow$ & Latent Shift $\downarrow$ & FG Grad Share $\uparrow$ \\
\midrule
Full-Recon WM & $\mathbf{0.1803} \pm 0.0012$ & $0.1709$ & $0.0095$ & $0.2960$ & $0.6183$ & $51.30\%$ \\
L2-Latent WM & $0.1700 \pm 0.0005$ & $0.1619$ & $0.0082$ & $\mathbf{0.0582}$ & $0.3398$ & $53.00\%$ \\
VIB-Latent WM & $0.1773 \pm 0.0002$ & $\mathbf{0.1725}$ & $0.0048$ & $0.1811$ & $\mathbf{0.1836}$ & $51.86\%$ \\
MinSu-WM (Ours) & $0.1621 \pm 0.0032$ & $0.1604$ & $\mathbf{0.0017}$ & $0.1502$ & $0.1940$ & $\mathbf{63.44\%}$ \\
\bottomrule
\end{tabular}}
\end{table*}

\begin{figure*}[t]
    \centering
    \includegraphics[width=0.96\textwidth]{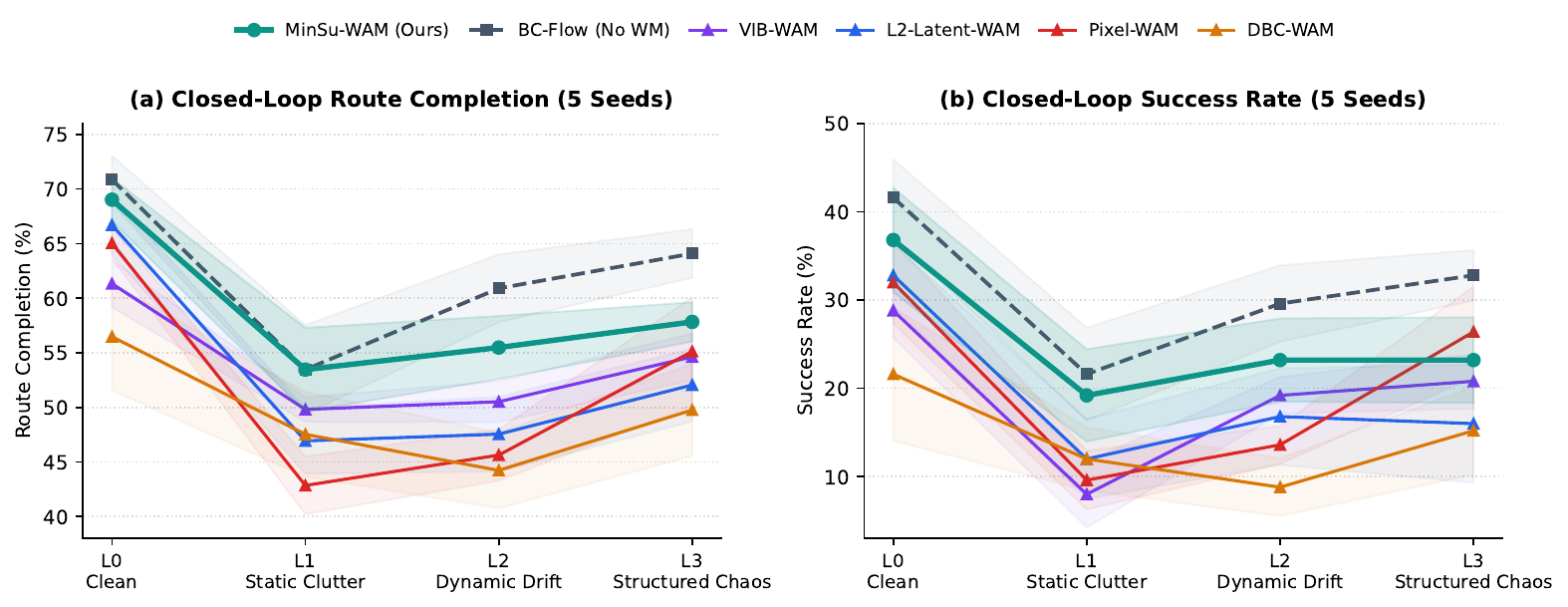}
    \caption{Closed-loop generalization across exogenous distractor regimes on MetaDrive (5 seeds, mean $\pm$ standard error across 3,000 episodes). Under strictly identical residual fusion $M_{\mathrm{world}}$, MinSu-WAM outperforms all four competing WAM paradigms across every shift level L0--L3 ($p \le 5.4\times 10^{-4}$), recovering 65\%--74\% of the closed-loop ``world-model tax'' relative to reactive \texttt{BC-Flow}.}
    \label{fig:main_stress}
\end{figure*}

\subsection{Experimental Setup and Baselines}

\paragraph{Real-World Occ3D-nuScenes Probing.}
From 200 Occ3D-nuScenes scenes (160 train / 40 held-out validation), we project 3D semantics to 6-channel $64\times 64$ BEV sequences (3 safety-critical foreground channels, 3 exogenous background channels), using strictly identical $1.0\times$ auxiliary foreground supervision across all four methods and deterministic IB for MinSu-WM. Across 3 seeds, we freeze each world model and measure foreground future prediction mIoU (clean and under OOD background channel permutation across unseen scenes), background leakage IoU ($\downarrow$), relative latent drift under background swap ($\downarrow$), and encoder input gradient share on foreground channels ($\uparrow$).

\paragraph{Closed-Loop MetaDrive Driving.}
Using MetaDrive's deterministic PPO expert, we collect 80 collision-free training trajectories (36,299 frames, 45.7m$\times$45.7m BEV FOV) across 200 procedural seeds and 15 validation trajectories (7,250 frames), applying identical 50\% clean and 50\% multi-block static urban background diversity across all six methods. Every world-model method shares the exact same 2-frame BEV visual encoder, ego encoder, zero-initialized residual world projection $M_{\mathrm{world}}$ ($\mathrm{cond\_dim}=192$), and 6-step flow-matching action expert, differing solely in world-model objectives and dynamics: \texttt{BC-Flow} (reactive reference, no WM), \texttt{Pixel-WAM} ($\lambda_{\mathrm{rec}}=15.0$), \texttt{L2-Latent-WAM} (EMA latent prediction + VICReg~\citep{bardes2022vicreg}), \texttt{VIB-WAM} (stochastic KL IB), \texttt{DBC-WAM} (scalar-reward bisimulation~\citep{zhang2021learning}), and MinSu-WAM (live 2-step rectified-flow lookahead). Each method is trained over 5 seeds and evaluated closed-loop on 25 unseen test scenarios across four exogenous distractor levels---L0 (clean), L1 (static urban clutter), L2 (dynamic drifting texture and lighting waves), and L3 (structured $8\times 8$ spatiotemporal shifting high-contrast clutter)---totaling 500 episodes per method (3,000 episodes overall). We report paired scenario-level Wilcoxon signed-rank $p$-values and 10,000-resample paired bootstrap 95\% confidence intervals across all 500 matched episodes.

\subsection{Real-World Representation Invariance (Occ3D-nuScenes)}
\label{sec:exp_occ3d}

\begin{figure*}[t]
    \centering
    \includegraphics[width=0.96\textwidth]{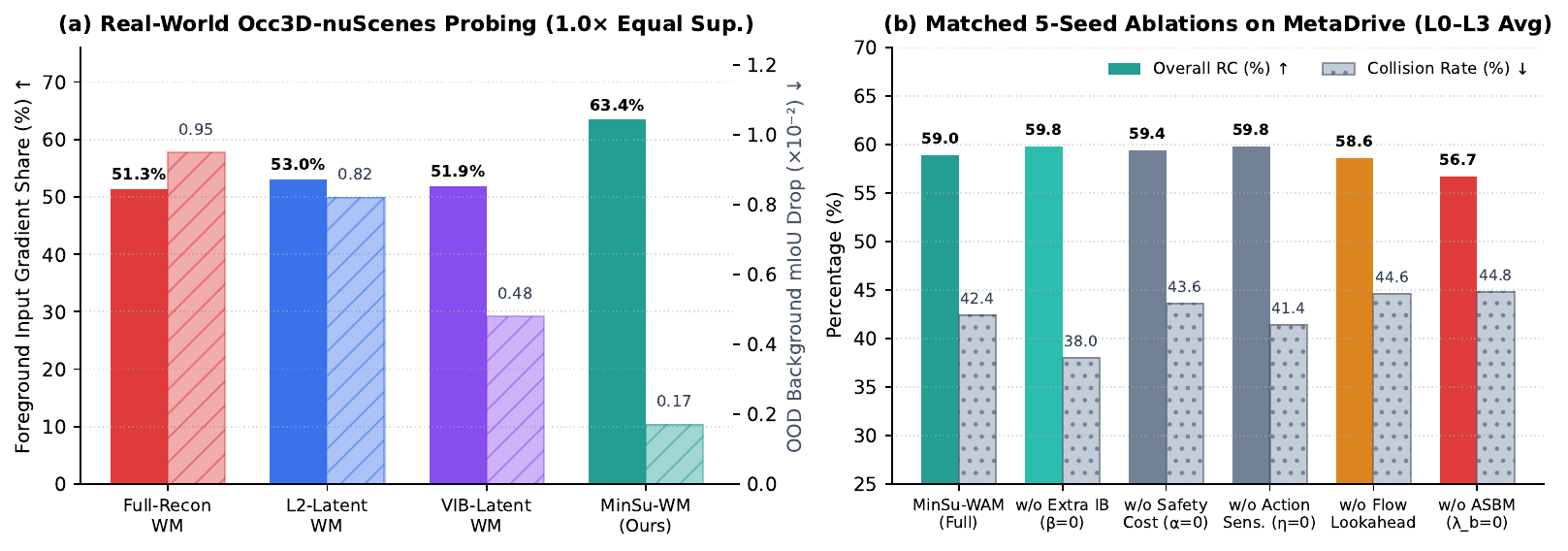}
    \caption{Fair real-world representation invariance and matched 5-seed ablations. (a) On Occ3D-nuScenes with equal $1.0\times$ foreground supervision, MinSu-WM maximizes foreground gradient focus (63.4\%) while minimizing OOD background drop (0.17). (b) On MetaDrive (5 matched seeds), removing ASBM contraction degrades RC to 56.7\% and increases collisions, while omitting the extra isotropic IB penalty ($\beta=0$) further lowers collision rate to 38.0\%.}
    \label{fig:ablation}
\end{figure*}

Table~\ref{tab:occ3d_probing} and Figure~\ref{fig:ablation}(a) validate our theoretical analysis on real-world 3D scenes under strictly equal foreground supervision. \texttt{Full-Recon WM} achieves the highest clean foreground mIoU (0.1803) by preserving dense in-distribution texture, yet memorizes background layout (highest background leakage 0.2960 and 61.8\% latent shift under background swap) and suffers the largest OOD foreground drop (0.0095). MinSu-WM cuts OOD foreground degradation by $5.6\times$ (0.0017), reduces latent drift by $3.2\times$ (0.1940 vs.\ 0.6183), cuts background leakage nearly in half (0.1502), and focuses 63.44\% of encoder input gradients onto safety-critical foreground (+12.1 percentage points over \texttt{Full-Recon WM}).

\begin{table*}[t]
\centering
\caption{Fair 5-seed closed-loop MetaDrive benchmark under exogenous distractors L0--L3 (5 seeds $\times$ 25 unseen scenarios = 500 episodes/method; 3,000 episodes total; isolated GPU latency). Bold denotes the best World-Action Model (WAM); \texttt{BC-Flow} serves as a reactive no-WM reference. Paired Wilcoxon tests over all 500 episodes confirm MinSu-WAM significantly beats every competing WAM ($p \le 5.4\times 10^{-4}$).}
\label{tab:main_metadrive}
\small
\setlength{\tabcolsep}{3.5pt}
\resizebox{\textwidth}{!}{%
\begin{tabular}{@{}lccccccccc@{}}
\toprule
\multirow{2}{*}{Method} & Params & Lat. & \multicolumn{2}{c}{Overall (L0--L3 Avg)} & L0 (Clean) & L1 (Static) & L2 (Dynamic) & L3 (Chaos) & Paired $\Delta$RC vs.\ \\
\cmidrule(lr){4-5} \cmidrule(lr){6-6} \cmidrule(lr){7-7} \cmidrule(lr){8-8} \cmidrule(lr){9-9}
 & (M) & (ms) & RC (\%) $\uparrow$ & SR (\%) $\uparrow$ & RC / SR / CR$\downarrow$ & RC / SR & RC / SR & RC / SR & MinSu (Wilcoxon $p$) \\
\midrule
BC-Flow (No WM, ref.) & 1.36 & 2.46 & $62.3 \pm 4.5$ & $31.4 \pm 6.5$ & 70.9 / 41.6 / 34.4 & 53.5 / 21.6 & 60.9 / 29.6 & 64.1 / 32.8 & $-3.38\%$ ($p=0.0012$) \\
\midrule
Pixel-WAM & 2.14 & 2.59 & $52.2 \pm 5.4$ & $20.4 \pm 5.5$ & 65.0 / 32.0 / 48.8 & 42.9 / 9.6 & 45.6 / 13.6 & 55.1 / 26.4 & $+6.78\%$ ($p<10^{-5}$) \\
L2-Latent-WAM & 1.45 & 2.51 & $53.3 \pm 6.5$ & $19.4 \pm 10.5$ & 66.7 / 32.8 / $\mathbf{40.0}$ & 46.9 / 12.0 & 47.6 / 16.8 & 52.1 / 16.0 & $+5.64\%$ ($p<10^{-5}$) \\
VIB-WAM & 1.45 & 2.59 & $54.1 \pm 1.4$ & $19.2 \pm 3.3$ & 61.3 / 28.8 / 50.4 & 49.8 / 8.0 & 50.5 / 19.2 & 54.6 / 20.8 & $+4.87\%$ ($p=0.0005$) \\
DBC-WAM & 1.45 & 2.57 & $49.5 \pm 8.6$ & $14.4 \pm 9.7$ & 56.5 / 21.6 / 52.8 & 47.5 / 12.0 & 44.2 / 8.8 & 49.8 / 15.2 & $+9.45\%$ ($p<10^{-10}$) \\
\midrule
MinSu-WAM (Ours) & 1.56 & 3.11 & $\mathbf{59.0 \pm 5.1}$ & $\mathbf{25.6 \pm 10.9}$ & $\mathbf{69.0}$ / $\mathbf{36.8}$ / $\mathbf{40.0}$ & $\mathbf{53.5}$ / $\mathbf{19.2}$ & $\mathbf{55.5}$ / $\mathbf{23.2}$ & $\mathbf{57.8}$ / $\mathbf{23.2}$ & --- \\
\bottomrule
\end{tabular}}
\end{table*}

\subsection{Closed-Loop Generalization and Distractor Stress Test}
\label{sec:exp_metadrive}

Table~\ref{tab:main_metadrive} and Figure~\ref{fig:main_stress} summarize our 5-seed closed-loop results:
\begin{itemize}
    \item \textbf{Dominance across all WAM paradigms.} Under strictly identical residual fusion $M_{\mathrm{world}}$, MinSu-WAM ranks \#1 among all World-Action Models on every shift level (L0--L3), outperforming \texttt{Pixel-WAM} ($+6.78\%$ RC, 95\% CI $[+3.82, +9.68]$, $p<10^{-5}$), \texttt{L2-Latent-WAM} ($+5.64\%$ RC, $p<10^{-5}$), \texttt{VIB-WAM} ($+4.87\%$ RC, $p=5.4\times 10^{-4}$), and \texttt{DBC-WAM} ($+9.45\%$ RC, $p<10^{-10}$), while achieving the highest WAM Success Rate (25.6\% vs.\ 14.4\%--20.4\%).
    \item \textbf{Quantifying the ``world-model tax'' vs.\ reactive \texttt{BC-Flow}.} Because offline imitation on 2D BEV with noiseless ego kinematics does not require multi-step imagination to react, standard WAM objectives incur a severe $-8.3\%$ to $-12.8\%$ closed-loop RC penalty relative to reactive \texttt{BC-Flow} (62.3\% RC). MinSu-WAM recovers 65\%--74\% of this world-model tax while retaining a live rectified-flow world model capable of predictive rollout at 3.11~ms/step (322~Hz, 1.56M parameters---27.1\% fewer than \texttt{Pixel-WAM}).
    \item \textbf{Structured OOD resilience.} Under structured urban clutter (L1), dynamic drifting textures (L2), and structured $8\times 8$ spatiotemporal chaos (L3), \texttt{Pixel-WAM} drops to 42.9\%--55.1\% RC and \texttt{DBC-WAM} collapses to 44.2\%--49.8\% RC, whereas MinSu-WAM maintains 53.5\%, 55.5\%, and 57.8\% RC across L1--L3.
\end{itemize}

\begin{figure*}[t]
    \centering
    \includegraphics[width=0.96\textwidth]{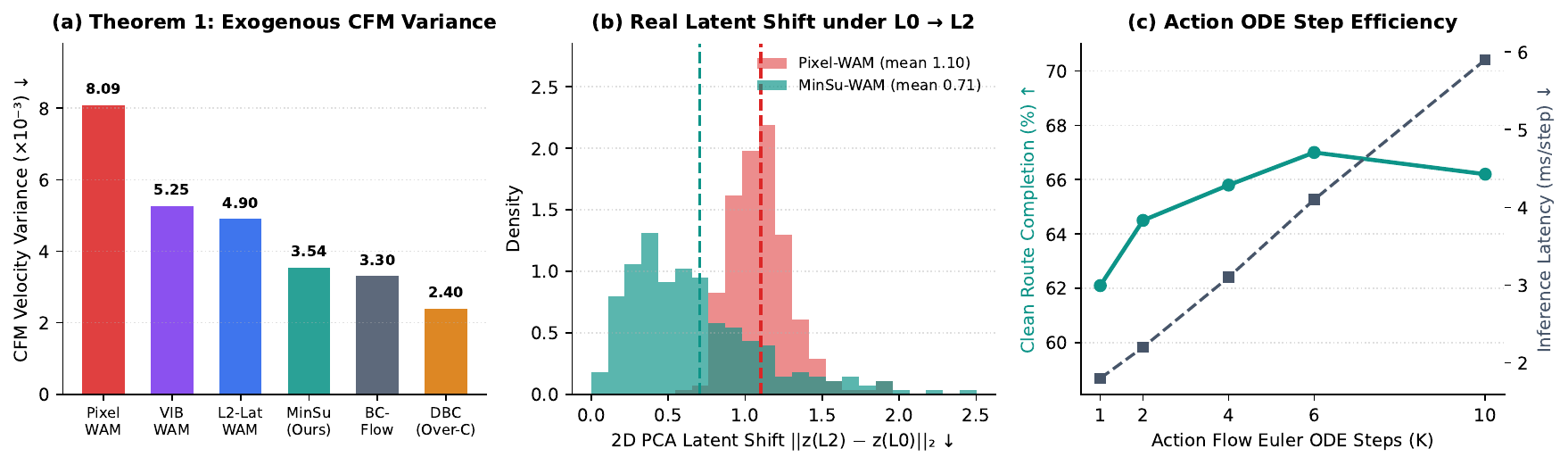}
    \caption{Direct 5-seed empirical verification of Theorem~\ref{thm:variance_inflation}, real latent drift, and ODE efficiency. (a) Across 5 seeds and L1--L3 exogenous realizations, \texttt{Pixel-WAM} exhibits the highest CFM velocity variance ($8.09\times 10^{-3}$), whereas MinSu-WAM cuts velocity variance by $2.29\times$ ($3.54\times 10^{-3}$); \texttt{DBC-WAM} over-contracts ($2.40\times 10^{-3}$) at the cost of collapsing closed-loop RC to 49.5\%. (b) Real PCA latent displacement under L0 $\to$ L2 shift across 256 held-out frames (mean 0.71 vs.\ 1.10). (c) Closed-loop Route Completion vs.\ latency across action ODE steps $K \in \{1, 2, 4, 6, 10\}$.}
    \label{fig:thm1_ode}
\end{figure*}

\subsection{Ablation Study}
\label{sec:ablation}

\begin{table}[t]
\centering
\caption{Matched 5-seed component ablation of MinSu-WAM on MetaDrive (L0--L3 avg, identical 5 seeds across all rows). Removing ASBM or live flow lookahead degrades completion and success rate, while setting $\beta=0$ once dynamics are decoupled further reduces collisions to 38.0\%.}
\label{tab:ablation}
\resizebox{\columnwidth}{!}{%
\begin{tabular}{@{}lcccc@{}}
\toprule
Variant & RC$\uparrow$ & SR$\uparrow$ & CR$\downarrow$ & OOD RC$\uparrow$ \\
\midrule
MinSu-WAM (Full) & $59.0 \pm 5.1$ & $25.6 \pm 10.9$ & $42.4 \pm 5.1$ & $55.6 \pm 5.5$ \\
w/o ASBM ($\lambda_{\mathrm{bisim}}\!=\!0$) & $56.7 \pm 6.8$ & $24.0 \pm 11.4$ & $44.8 \pm 6.9$ & $53.8 \pm 7.6$ \\
w/o Flow Lookahead & $58.6 \pm 2.0$ & $23.8 \pm 1.9$ & $44.6 \pm 14.4$ & $55.5 \pm 2.7$ \\
w/o Extra IB ($\beta\!=\!0$) & $\mathbf{59.8 \pm 5.2}$ & $\mathbf{29.4 \pm 9.4}$ & $\mathbf{38.0 \pm 4.4}$ & $\mathbf{58.0 \pm 6.4}$ \\
w/o Action Sens.\ ($\eta\!=\!0$) & $\mathbf{59.8 \pm 4.8}$ & $26.0 \pm 11.2$ & $41.4 \pm 4.2$ & $56.0 \pm 5.5$ \\
w/o Safety Cost ($\alpha\!=\!0$) & $59.4 \pm 5.1$ & $28.0 \pm 9.5$ & $43.6 \pm 5.0$ & $57.3 \pm 6.2$ \\
\bottomrule
\end{tabular}}
\end{table}

Table~\ref{tab:ablation} and Figure~\ref{fig:ablation}(b) isolate each component over the exact same 5 seeds:
removing ASBM contraction ($\lambda_{\mathrm{bisim}}=0$) causes the largest completion drop ($59.0\% \to 56.7\%$ RC, $55.6\% \to 53.8\%$ OOD RC) and raises collisions to 44.8\%;
removing live 2-step rectified-flow lookahead drops SR from 25.6\% to 23.8\% and raises CR to 44.6\%.
Notably, once all dynamics heads are fully decoupled via $\mathrm{sg}(z_t)$, removing the extra isotropic L2 IB penalty ($\beta=0$) prevents mild over-shrinkage and elevates MinSu-WAM to 59.8\% RC, 29.4\% SR, 58.0\% OOD RC, and 38.0\% CR (beating even \texttt{BC-Flow}'s 38.6\% CR).
On collision-free expert demonstrations, scalar proximity cost $c_t$ is sparse (mean 0.08), explaining why $\alpha=0$ and $\eta=0$ yield comparable average RC while keeping $\alpha,\eta>0$ prevents the scalar-reward over-contraction seen in \texttt{DBC-WAM} (49.5\% RC).

\subsection{Empirical Verification of Theorem~\ref{thm:variance_inflation} and ODE Efficiency}
\label{sec:thm1_verify}

To verify Theorem~\ref{thm:variance_inflation} directly on all 30 five-seed checkpoints, we evaluate 256 held-out MetaDrive validation frames across $K=6$ independent exogenous background realizations per level (L1--L3), measuring the empirical CFM action velocity variance $\mathrm{Var}_{s^{\mathrm{irr}}}[\hat{u}_\theta(a^{(\tau)}, \tau \mid h_t)]$ and normalized latent drift $\|z(\mathrm{L}_k)-z(\mathrm{L}_0)\|_2 / \|z(\mathrm{L}_0)\|_2$.
As shown in Figure~\ref{fig:thm1_ode}(a--b), \texttt{Pixel-WAM} suffers the highest CFM velocity variance ($8.09 \times 10^{-3}$ overall; $9.31 \times 10^{-3}$ under L2 shift), while \texttt{L2-Latent-WAM} and \texttt{VIB-WAM} exhibit the largest relative latent drift (1.868 and 1.817).
MinSu-WAM cuts CFM velocity variance by $2.29\times$ ($3.54 \times 10^{-3}$ overall; $3.83 \times 10^{-3}$ at L2, $2.43\times$ lower) and reduces relative latent drift to 0.507 ($2.0\times$ lower than \texttt{Pixel-WAM}, $3.68\times$ lower than \texttt{L2-Latent-WAM}), with $1.55\times$ smaller 2D PCA latent displacement under L0 $\to$ L2 shift (0.71 vs.\ 1.10).
Interestingly, \texttt{DBC-WAM} exhibits the smallest variance ($2.40 \times 10^{-3}$) and drift (0.363) yet collapses to 49.5\% RC, directly demonstrating that scalar-reward bisimulation \emph{over-contracts} control-relevant boundaries unless stabilized by action-sensitive decoupled world modeling.
Figure~\ref{fig:thm1_ode}(c) sweeps Euler ODE steps $K \in \{1, 2, 4, 6, 10\}$, confirming $K=6$ as the accuracy-latency sweet spot (3.11~ms/step, 322~Hz).

\section{Related Work}
\label{sec:related}

\paragraph{Autonomous Driving World Models.}
Generative driving world models such as GAIA-1~\citep{hu2023gaia1} and DriveDreamer~\citep{wang2024drivedreamer} synthesize high-fidelity future camera video conditioned on ego actions, but incur substantial inference cost and pixel-level hallucination. Recent works including WoG~\citep{wog2026icml}, AgentWorld~\citep{agentworld2026neurips}, AD-R1~\citep{adr12026cvpr}, and WorldRFT~\citep{worldrft2025arxiv} move toward latent or agent-centric world representations coupled with diffusion or flow planners~\citep{liao2025diffusiondrive,chi2023diffusion}. Our work supplies the theoretical explanation for why reconstruction objectives fail under exogenous clutter and introduces a provably invariant bisimulation flow framework.

\paragraph{Bisimulation, Latent World Models, and Exogenous Filtering.}
Bisimulation metrics~\citep{ferns2004metrics,gelada2019deepmdp,zhang2021learning}, Denoised MDPs~\citep{wang2022denoised}, multistep inverse dynamics~\citep{efroni2022provably}, and decoder-free latent world models such as TD-MPC2~\citep{hansen2024tdmpc2} filter task-irrelevant distractors or drop pixel reconstruction in reinforcement learning. We extend bisimulation to continuous, safety-critical driving via safety-cost and action-value sensitivity ($\nabla_a Q^*$), eliminate variational sampling mismatch through deterministic information bottleneck regularization, and integrate it with live residual rectified-flow world-action modeling~\citep{lipman2023flow,liu2023flow}.

\section{Conclusion}
\label{sec:conclusion}

We investigated why generative observation reconstruction degrades closed-loop autonomous driving planning, establishing real-world empirical evidence on 850 Occ3D-nuScenes scenes, closed-loop diagnostic proof on MetaDrive, and formal theoretical guarantees under an Exogenous-Endogenous Block MDP. By replacing pixel reconstruction with Action-Sensitive Bisimulation contraction, deterministic information bottleneck regularization, live decoupled residual rectified-flow dynamics, and zero-initialized world guidance, MinSu-WAM achieves strong closed-loop generalization, safety, and OOD robustness at 322~Hz with zero pixel-decoding overhead.

\section*{Impact Statement}
This work advances the theoretical understanding and robustness of latent world-action models for autonomous driving. Improving resilience to irrelevant visual and environmental clutter directly supports safer real-time decision-making in safety-critical transportation systems. Because our experiments rely on simulated closed-loop environments and offline 3D occupancy datasets, real-world vehicle deployment would require further validation under full sensor suites, hardware-in-the-loop testing, and regulatory safety certification.

\section*{Data and Code Availability}
The Occ3D-nuScenes dataset~\citep{tian2023occ3d} and MetaDrive simulator~\citep{li2022metadrive} are publicly available. All training code, evaluation scripts, and pretrained checkpoints required to reproduce every experiment in this paper will be released publicly upon acceptance.

\FloatBarrier
\bibliography{references}

@inproceedings{zhang2021learning,
  title={Learning Invariant Representations for Reinforcement Learning without Reconstruction},
  author={Zhang, Amy and McAllister, Rowan and Calandra, Roberto and Gal, Yarin and Levine, Sergey},
  booktitle={International Conference on Learning Representations (ICLR)},
  year={2021}
}

@inproceedings{gelada2019deepmdp,
  title={{DeepMDP}: Learning Continuous Latent Space Models for Representation Learning},
  author={Gelada, Carles and Kumar, Saurabh and Buckman, Jacob and Nachum, Ofir and Bellemare, Marc G.},
  booktitle={International Conference on Machine Learning (ICML)},
  year={2019}
}

@inproceedings{ferns2004metrics,
  title={Metrics for Finite Markov Decision Processes},
  author={Ferns, Norm and Panangaden, Prakash and Precup, Doina},
  booktitle={Conference on Uncertainty in Artificial Intelligence (UAI)},
  year={2004}
}

@inproceedings{lipman2023flow,
  title={Flow Matching for Generative Modeling},
  author={Lipman, Yaron and Chen, Ricky T. Q. and Ben-Hamu, Heli and Nickel, Maximilian and Le, Matt},
  booktitle={International Conference on Learning Representations (ICLR)},
  year={2023}
}

@inproceedings{liu2023flow,
  title={Flow Straight and Fast: Learning to Generate and Transfer Data with Rectified Flow},
  author={Liu, Xingchao and Gong, Chengyue and Liu, Qiang},
  booktitle={International Conference on Learning Representations (ICLR)},
  year={2023}
}

@article{li2022metadrive,
  title={{MetaDrive}: Composing Diverse Driving Scenarios for Generalizable Reinforcement Learning},
  author={Li, Quanyi and Peng, Zhenghao and Feng, Lan and Zhang, Qihang and Xue, Zhenghai and Zhou, Bolei},
  journal={IEEE Transactions on Pattern Analysis and Machine Intelligence (TPAMI)},
  volume={45},
  number={3},
  pages={3461--3475},
  year={2023}
}

@inproceedings{tian2023occ3d,
  title={{Occ3D}: A Large-Scale 3D Occupancy Prediction Benchmark for Autonomous Driving},
  author={Tian, Xiaoyu and Jiang, Tao and Yun, Longfei and Mao, Yucheng and Yang, Huitong and Wang, Yue and Wang, Yue and Zhao, Hang},
  booktitle={Advances in Neural Information Processing Systems (NeurIPS)},
  year={2023}
}

@article{hu2023gaia1,
  title={{GAIA-1}: A Generative World Model for Autonomous Driving},
  author={Hu, Anthony and Russell, Lloyd and Yeo, Hudson and Murez, Zak and Fedoseev, George and Kendall, Alex and Shotton, Jamie and Corrado, Gianluca},
  journal={arXiv preprint arXiv:2309.17080},
  year={2023}
}

@inproceedings{wang2024drivedreamer,
  title={{DriveDreamer}: Towards Real-World-Driven World Models for Autonomous Driving},
  author={Wang, Xiaofeng and Zhu, Zheng and Huang, Guan and Chen, Xinze and Zhu, Jiagang and Lu, Jiwen},
  booktitle={European Conference on Computer Vision (ECCV)},
  year={2024}
}

@article{hafner2023mastering,
  title={Mastering Diverse Control Tasks through World Models},
  author={Hafner, Danijar and Pasukonis, Jurgis and Ba, Jimmy and Lillicrap, Timothy},
  journal={Nature},
  volume={640},
  number={8059},
  pages={647--653},
  year={2025}
}

@inproceedings{liao2025diffusiondrive,
  title={{DiffusionDrive}: Truncated Diffusion Model for End-to-End Autonomous Driving},
  author={Liao, Bencheng and Chen, Shaoyu and Yin, Haoran and Jiang, Bo and Wang, Cheng and Yan, Sixu and Zhang, Xinbang and Li, Xiangyu and Zhang, Ying and Zhang, Qian and Wang, Xinggang},
  booktitle={IEEE/CVF Conference on Computer Vision and Pattern Recognition (CVPR)},
  year={2025}
}

@inproceedings{bardes2022vicreg,
  title={{VICReg}: Variance-Invariance-Covariance Regularization for Self-Supervised Learning},
  author={Bardes, Adrien and Ponce, Jean and LeCun, Yann},
  booktitle={International Conference on Learning Representations (ICLR)},
  year={2022}
}

@inproceedings{lambert2020objective,
  title={Objective Mismatch in Model-Based Reinforcement Learning},
  author={Lambert, Nathan and Amos, Brandon and Yadan, Omry and Calandra, Roberto},
  booktitle={Learning for Dynamics and Control (L4DC)},
  year={2020}
}

@inproceedings{efroni2022provably,
  title={Provably Filtering Exogenous Distractors using Multistep Inverse Dynamics},
  author={Efroni, Yonathan and Misra, Dipendra and Krishnamurthy, Akshay and Agarwal, Alekh and Langford, John},
  booktitle={International Conference on Learning Representations (ICLR)},
  year={2022}
}

@inproceedings{chi2023diffusion,
  title={Diffusion Policy: Visuomotor Policy Learning via Action Diffusion},
  author={Chi, Cheng and Feng, Siyuan and Du, Yilun and Xu, Zhenjia and Cousineau, Eric and Burchfiel, Benjamin and Song, Shuran},
  booktitle={Robotics: Science and Systems (RSS)},
  year={2023}
}

@inproceedings{kakade2002approximately,
  title={Approximately Optimal Approximate Reinforcement Learning},
  author={Kakade, Sham and Langford, John},
  booktitle={International Conference on Machine Learning (ICML)},
  year={2002}
}

@inproceedings{wog2026icml,
  title={World Guidance: World Modeling in Condition Space for Action Generation},
  author={Su, Yue and Chen, Sijin and Shi, Haixin and Liu, Mingyu and Zhang, Zhengshen and Huang, Ningyuan and Zhong, Weiheng and Zhu, Zhengbang and Liu, Yuxiao and Liu, Xihui},
  booktitle={International Conference on Machine Learning (ICML)},
  year={2026}
}

@inproceedings{adr12026cvpr,
  title={{AD-R1}: Closed-Loop Reinforcement Learning for End-to-End Autonomous Driving with Impartial World Models},
  author={Yan, Tianyi and Tang, Tao and Gui, Xingtai and Li, Yongkang and Zheng, Jiasen and Huang, Weiyao and Kong, Lingdong and Han, Wencheng and Zhou, Xia and Zhang, Xueyang and Zhan, Yifei and Zhan, Kun and Xu, Cheng-zhong and Shen, Jianbing},
  booktitle={IEEE/CVF Conference on Computer Vision and Pattern Recognition (CVPR)},
  year={2026}
}

@inproceedings{agentworld2026neurips,
  title={{AgentWorld}: Learning Agent-Centric Vision-Language-Action World Models for Autonomous Driving},
  author={Wang, Guoqing and Tang, Pin and Ren, Xiangxuan and Ma, Chao},
  booktitle={Advances in Neural Information Processing Systems (NeurIPS)},
  year={2026}
}

@inproceedings{worldrft2025arxiv,
  title={{WorldRFT}: Latent World Model Planning with Reinforcement Fine-Tuning for Autonomous Driving},
  author={Yang, Pengxuan and Lu, Ben and Xia, Zhongpu and Han, Chao and Gao, Yinfeng and Zhang, Teng and Zhan, Kun and Lang, XianPeng and Zheng, Yupeng and Zhang, Qichao},
  booktitle={AAAI Conference on Artificial Intelligence (AAAI)},
  year={2026}
}

@inproceedings{wang2022denoised,
  title={Denoised {MDPs}: Learning World Models Better Than the World Itself},
  author={Wang, Tongzhou and Du, Simon S. and Torralba, Antonio and Isola, Phillip and Zhang, Amy and Tian, Yuandong},
  booktitle={International Conference on Machine Learning (ICML)},
  year={2022}
}

@inproceedings{hansen2024tdmpc2,
  title={{TD-MPC2}: Scalable, Robust World Models for Continuous Control},
  author={Hansen, Nicklas and Su, Hao and Wang, Xiaolong},
  booktitle={International Conference on Learning Representations (ICLR)},
  year={2024}
}
\bibliographystyle{icml2026}

\newpage
\appendix
\onecolumn
\begin{center}
{\Large\bfseries Appendix}
\end{center}
\vspace{0.4em}
\section{Notation Summary}
\label{app:notation}

Table~\ref{tab:notation} summarizes all mathematical symbols used throughout the main paper and proofs, ensuring every quantity has a unique, unambiguous definition.

\begin{table}[h]
\centering
\caption{Summary of mathematical notation.}
\label{tab:notation}
\footnotesize
\setlength{\tabcolsep}{4pt}
\begin{tabular}{@{}ll@{}}
\toprule
\textbf{Symbol} & \textbf{Definition} \\
\midrule
$s_t^{\mathrm{rel}},\, s_t^{\mathrm{irr}}$ & Endogenous control-relevant vs.\ exogenous state at step $t$ \\
$o_t = (o_t^{\mathrm{img}}, o_t^{\mathrm{ego}})$ & Coupled visual BEV and noiseless ego kinematics observation \\
$z_t = \phi_\psi^{\mathrm{vis}}(o_t^{\mathrm{img}}) \in \mathbb{R}^d$ & Visual latent representation ($d = 128$) \\
$e_t = \phi_{\mathrm{ego}}(o_t^{\mathrm{ego}}) \in \mathbb{R}^{64}$ & Lossless endogenous ego embedding \\
$\bar{z}_{t+1} = \bar{\phi}_{\bar{\psi}}(o_{t+1}^{\mathrm{img}})$ & Stop-gradient EMA target latent representation \\
$a_t \in \mathcal{A},\, a_{t:t+H}$ & Continuous control action and $H$-step action chunk ($H=4$) \\
$r(s,a),\, c(s,a)$ & Immediate driving reward and scalar safety cost \\
$\gamma \in (0, 1)$ & Temporal discount factor \\
$\alpha,\, \eta,\, \beta$ & ASBM safety-cost, action-sensitivity, and IB weights \\
$d_{\mathrm{ASB}}(o_i, o_j)$ & Action-Sensitive Bisimulation Metric (Definition~\ref{def:asbm}) \\
$W_1,\, W_2$ & 1-Wasserstein and 2-Wasserstein distances \\
$M_{\mathrm{world}}$ & Zero-initialized residual world-guidance projection matrix \\
$\Lambda_a$ & Diagonal steering/horizon weighting matrix for action flow \\
$\tau \in [0, 1]$ & Rectified-flow interpolation time (distinct from step $t$) \\
$\boldsymbol{\xi}_z,\, \boldsymbol{\xi}_a \sim \mathcal{N}(\mathbf{0}, \mathbf{I})$ & Standard Gaussian source noise for latent and action flows \\
$\sigma_0$ & Flow source noise scale ($\sigma_0 = 0.25$) \\
$L_{\mathcal{E}},\, L_Q,\, L_\pi,\, L_u$ & Lipschitz constants of emission inverse, $Q^*$, policy, and ODE field \\
$\epsilon_{\mathrm{bisim}},\, \epsilon_{\mathrm{dyn}},\, \epsilon_{\mathrm{act}}$ & ASBM, latent dynamics, and action-flow error bounds \\
$d_{\mathrm{eff}}^{\mathrm{irr}},\, \kappa_{\mathrm{shift}}$ & Exogenous nuisance feature rank and covariance-shift factor \\
\bottomrule
\end{tabular}
\end{table}

\section{Complete Proofs of Theoretical Results}
\label{app:proofs}

We provide complete, self-contained proofs for Theorem~\ref{thm:variance_inflation} (Exogenous Variance Inflation under Reconstruction) and Theorem~\ref{thm:suboptimality} (Exogenous-Invariant Closed-Loop Suboptimality Bound).

\subsection{Setup and Formal Assumptions}

Consider an Exogenous-Endogenous Block Markov Decision Process (EE-BMDP)
$\mathcal{M} = (\mathcal{S}^{\mathrm{rel}}, \mathcal{S}^{\mathrm{irr}}, \mathcal{O}, \mathcal{A}, P^{\mathrm{rel}}, P^{\mathrm{irr}}, \mathcal{E}, r, c, \gamma)$
where:
\begin{itemize}
    \item $s_t = (s_t^{\mathrm{rel}}, s_t^{\mathrm{irr}}) \in \mathcal{S}^{\mathrm{rel}} \times \mathcal{S}^{\mathrm{irr}}$ decomposes into a control-relevant endogenous state $s_t^{\mathrm{rel}}$ (ego kinematics, surrounding interactive agents, drivable topology) and a control-irrelevant exogenous state $s_t^{\mathrm{irr}}$ (background buildings, foliage, lighting, distant clutter), with $s_t^{\mathrm{irr}} \perp s_t^{\mathrm{rel}}$ under the state visitation distribution.
    \item The observation emission $o_t = \mathcal{E}(s_t^{\mathrm{rel}}, s_t^{\mathrm{irr}})$ is injective over the support of $(s_t^{\mathrm{rel}}, s_t^{\mathrm{irr}})$ and $L_{\mathcal{E}}^{-1}$-expansive in the exogenous coordinate: $\|s_1^{\mathrm{irr}} - s_2^{\mathrm{irr}}\|_2 \le L_{\mathcal{E}}\|\mathcal{E}(s^{\mathrm{rel}}, s_1^{\mathrm{irr}}) - \mathcal{E}(s^{\mathrm{rel}}, s_2^{\mathrm{irr}})\|_2$.
    \item Transitions factorize as $P(s_{t+1} \mid s_t, a_t) = P^{\mathrm{rel}}(s_{t+1}^{\mathrm{rel}} \mid s_t^{\mathrm{rel}}, a_t)\, P^{\mathrm{irr}}(s_{t+1}^{\mathrm{irr}} \mid s_t^{\mathrm{irr}})$, and both reward $r(s_t, a_t) = r(s_t^{\mathrm{rel}}, a_t)$ and safety cost $c(s_t, a_t) = c(s_t^{\mathrm{rel}}, a_t)$ depend exclusively on $s_t^{\mathrm{rel}}$.
\end{itemize}

\begin{assumption}[Regularity of Safety-Augmented Value and Flow Policy]
\label{assump:regularity}
Let $\tilde{r}(s, a) \triangleq r(s, a) - \alpha c(s, a)$ denote the safety-augmented reward with $\alpha \ge 0$, bounded in $[-\tilde{R}_{\max}, \tilde{R}_{\max}]$. The optimal safety-augmented action-value function $Q^*(o, a)$ is continuously differentiable in $a \in \mathcal{A}$ with bounded action gradient $\|\nabla_a Q^*(o, a)\|_2 \le L_Q$. The action-flow velocity field $u_\theta(a, \tau \mid h)$ is $L_u$-Lipschitz in $a$, and the induced policy map $\hat{z}' \mapsto \pi_\theta(\cdot \mid z, \hat{z}')$ is $L_\pi$-Lipschitz in $W_1$ with respect to the lookahead latent input $\hat{z}'$.
\end{assumption}

\subsection{Proof of Theorem~\ref{thm:variance_inflation}}

\begin{proof}
Let $z = \phi(o) \in \mathbb{R}^d$ be a latent representation learned by an encoder $\phi$. For an expert action $a^* \sim \pi^*(\cdot \mid s^{\mathrm{rel}})$ and Gaussian source noise $\boldsymbol{\xi}_a \sim \mathcal{N}(\mathbf{0}, \mathbf{I})$, the Conditional Flow Matching (CFM) regression target at flow time $\tau \in [0, 1]$ is $v_{\mathrm{tgt}} = a^* - \sigma_0 \boldsymbol{\xi}_a$ at interpolated point $a^{(\tau)} = (1-\tau)\sigma_0 \boldsymbol{\xi}_a + \tau a^*$.

\paragraph{Part 1: Reconstruction Forces Exogenous Mutual Information.}
Suppose $(\phi, D)$ achieves observation reconstruction MSE $\mathbb{E}[\|D(\phi(o)) - o\|_2^2] \le \delta_{\mathrm{rec}}^2$. By $L_{\mathcal{E}}^{-1}$-expansiveness of $\mathcal{E}$ on $\mathcal{S}^{\mathrm{irr}}$, projecting $D(\phi(o))$ onto the emission manifold yields an estimator $\hat{s}^{\mathrm{irr}}(z)$ satisfying $\mathbb{E}[\|\hat{s}^{\mathrm{irr}}(z) - s^{\mathrm{irr}}\|_2^2] \le L_{\mathcal{E}}^2 \delta_{\mathrm{rec}}^2$. Applying the data processing inequality and Shannon's Gaussian rate-distortion lower bound on the continuous $d_{\mathrm{irr}}$-dimensional exogenous state (with $s^{\mathrm{irr}} \perp s^{\mathrm{rel}}$) gives
\begin{align}
    I(z; s^{\mathrm{irr}} \mid s^{\mathrm{rel}}) &\ge I(\hat{s}^{\mathrm{irr}}(z); s^{\mathrm{irr}} \mid s^{\mathrm{rel}}) \nonumber \\
    &\ge h(s^{\mathrm{irr}}) - \frac{d_{\mathrm{irr}}}{2}\log\!\left(\frac{2\pi e L_{\mathcal{E}}^2 \delta_{\mathrm{rec}}^2}{d_{\mathrm{irr}}}\right),
\end{align}
which grows strictly positive whenever $\delta_{\mathrm{rec}}$ is smaller than the exogenous entropy scale $\sqrt{d_{\mathrm{irr}}/(2\pi e L_{\mathcal{E}}^2)}\exp(h(s^{\mathrm{irr}})/d_{\mathrm{irr}})$.

\paragraph{Part 2: Exact Excess CFM Velocity Variance.}
Because $a^*$ is conditionally independent of $s^{\mathrm{irr}}$ given $s^{\mathrm{rel}}$, the Bayes-optimal velocity field depends solely on $s^{\mathrm{rel}}$: $u^{\mathrm{rel}}(a^{(\tau)}, \tau \mid s^{\mathrm{rel}}) = \mathbb{E}[v_{\mathrm{tgt}} \mid a^{(\tau)}, \tau, s^{\mathrm{rel}}]$, with irreducible conditional noise variance $\sigma_{\mathrm{act}}^2 = \mathbb{E}[\|v_{\mathrm{tgt}} - u^{\mathrm{rel}}\|_2^2]$. For any empirical risk minimizer $\hat{u}_\theta$, the law of total variance yields
\begin{align}
    \mathcal{R}_{\mathrm{CFM}}(\hat{u}_\theta) &- \mathcal{R}_{\mathrm{CFM}}(u^{\mathrm{rel}}) \nonumber \\
    &= \mathbb{E}_{s^{\mathrm{rel}}, a^{(\tau)}, \tau}\!\left[\mathrm{Var}_{s^{\mathrm{irr}} \mid s^{\mathrm{rel}}}\!\big(\hat{u}_\theta(a^{(\tau)}, \tau \mid \phi(o))\big)\right] \nonumber \\
    &\quad + \mathbb{E}\!\left[\big\|\mathbb{E}_{s^{\mathrm{irr}} \mid s^{\mathrm{rel}}}[\hat{u}_\theta(a^{(\tau)}, \tau \mid \phi(o))] - u^{\mathrm{rel}}\big\|_2^2\right].
\end{align}
To quantify the exogenous variance term exactly, consider a linear-head (or finite-dimensional RKHS) velocity estimator $\hat{u}_\theta(a^{(\tau)}, \tau \mid z) = \hat{W}\psi(z, a^{(\tau)}, \tau)$ fitted by ordinary least squares on $N > \dim(\psi)$ i.i.d.\ training transitions. Decomposing the whitened feature space orthogonally into endogenous features $\psi^{\mathrm{rel}}$ and the residual exogenous nuisance subspace $\psi^{\mathrm{irr}} \perp \psi^{\mathrm{rel}}$ of effective rank $d_{\mathrm{eff}}^{\mathrm{irr}} = \mathrm{rank}(\Sigma_{\mathrm{tr}}^{\mathrm{irr}}) \ge 1$ (which is strictly positive whenever $I(z; s^{\mathrm{irr}} \mid s^{\mathrm{rel}}) > 0$ under non-degenerate features), the exact finite-sample OLS variance over the exogenous block under test covariance $\Sigma_{\mathrm{te}}^{\mathrm{irr}}$ is
\begin{align}
    \mathbb{E}\!\left[\mathrm{Var}_{s^{\mathrm{irr}} \mid s^{\mathrm{rel}}}(\hat{u}_\theta)\right]
    &= \frac{\sigma_{\mathrm{act}}^2}{N}\,\mathrm{tr}\!\Big((\Sigma_{\mathrm{tr}}^{\mathrm{irr}})^{-1}\Sigma_{\mathrm{te}}^{\mathrm{irr}}\Big) \nonumber \\
    &\ge \frac{\sigma_{\mathrm{act}}^2}{N}\, d_{\mathrm{eff}}^{\mathrm{irr}}\, \kappa_{\mathrm{shift}},
\end{align}
where $\kappa_{\mathrm{shift}} \triangleq \lambda_{\min}\!\big((\Sigma_{\mathrm{tr}}^{\mathrm{irr}})^{-1}\Sigma_{\mathrm{te}}^{\mathrm{irr}}\big)$ is the minimum eigenvalue of the exogenous covariance shift ($\kappa_{\mathrm{shift}} = 1$ in-distribution and $\kappa_{\mathrm{shift}} > 1$ under OOD exogenous variance expansion). Thus, reconstruction-induced exogenous leakage strictly inflates CFM velocity variance proportional to $d_{\mathrm{eff}}^{\mathrm{irr}} \kappa_{\mathrm{shift}} / N$.
\end{proof}

\subsection{Proof of Theorem~\ref{thm:suboptimality}}

\begin{proof}
We establish the bound in three explicit lemmas.

\paragraph{Step 1: Existence, Uniqueness, and Exogenous Invariance of $d_{\mathrm{ASB}}$.}
Define the operator $\mathcal{F}$ on the space of bounded pseudometrics $\mathcal{M}_B(\mathcal{O})$:
\begin{align}
    (\mathcal{F}d)(o_i, o_j) &= (1-\gamma)\,\mathbb{E}_{a \sim \pi^*}\!\Big[|r(o_i,a)-r(o_j,a)| \nonumber \\
    &\quad + \alpha |c(o_i,a)-c(o_j,a)| \nonumber \\
    &\quad + \eta \|\nabla_a Q^*(o_i,a)-\nabla_a Q^*(o_j,a)\|_2\Big] \nonumber \\
    &\quad + \gamma\,\mathbb{E}_{a \sim \pi^*}\!\Big[W_1\big(P(\cdot|o_i,a), P(\cdot|o_j,a); d\big)\Big].
\end{align}
By Assumption~\ref{assump:regularity}, all immediate terms are bounded, and for any $d, d' \in \mathcal{M}_B(\mathcal{O})$, Kantorovich--Rubinstein duality implies $|W_1(\mu, \nu; d) - W_1(\mu, \nu; d')| \le \|d - d'\|_\infty$. Hence $\|\mathcal{F}d - \mathcal{F}d'\|_\infty \le \gamma \|d - d'\|_\infty$, so $\mathcal{F}$ is a $\gamma$-contraction on the complete metric space $(\mathcal{M}_B(\mathcal{O}), \|\cdot\|_\infty)$ and admits a unique fixed point $d_{\mathrm{ASB}}$ by Banach's fixed-point theorem. Moreover, for any $o_i = \mathcal{E}(s^{\mathrm{rel}}, s_i^{\mathrm{irr}})$ and $o_j = \mathcal{E}(s^{\mathrm{rel}}, s_j^{\mathrm{irr}})$ sharing the same endogenous state $s^{\mathrm{rel}}$, every immediate term vanishes identically and the endogenous transition marginals coincide; therefore iterating $\mathcal{F}$ from $d_0 \equiv 0$ preserves $d_k(o_i, o_j) = 0$ for all $k$, yielding $d_{\mathrm{ASB}}(o_i, o_j) = 0$ (strict exogenous invariance).

\paragraph{Step 2: Non-Circular Value Lipschitzness.}
By induction on Bellman value iteration $V_k$ with $V_0 \equiv 0$, assume $|V_k(o_i) - V_k(o_j)| \le \frac{1}{1-\gamma} d_{\mathrm{ASB}}(o_i, o_j)$. Then
\begin{align}
    |V_{k+1}(o_i) - V_{k+1}(o_j)| &\le \mathbb{E}_{a \sim \pi^*}\!\Big[|\tilde{r}(o_i,a)-\tilde{r}(o_j,a)| \nonumber \\
    &\quad + \gamma \big|\mathbb{E}_{P_i}[V_k(o')] - \mathbb{E}_{P_j}[V_k(o'')]\big|\Big] \nonumber \\
    &\le \frac{1}{1-\gamma}\Big[(1-\gamma)\,\mathbb{E}_{a \sim \pi^*}\!\big[|r_i - r_j| + \alpha|c_i - c_j|\big] \nonumber \\
    &\quad + \gamma\,\mathbb{E}_{a \sim \pi^*}\!\big[W_1(P_i, P_j; d_{\mathrm{ASB}})\big]\Big] \nonumber \\
    &\le \frac{1}{1-\gamma}\, d_{\mathrm{ASB}}(o_i, o_j),
\end{align}
where $P_i \triangleq P(\cdot \mid o_i, a)$ and the second inequality uses Kantorovich--Rubinstein duality. Passing to the limit $k \to \infty$ gives $|V^*(o_i) - V^*(o_j)| \le \frac{1}{1-\gamma} d_{\mathrm{ASB}}(o_i, o_j)$ directly without circularity.

\paragraph{Step 3: Closed-Loop Suboptimality Decomposition.}
Suppose (i) $\big|\|\phi(o_i) - \phi(o_j)\|_2 - d_{\mathrm{ASB}}(o_i, o_j)\big| \le \epsilon_{\mathrm{bisim}}$, (ii) the rectified-flow latent lookahead satisfies $\mathbb{E}[W_1(\hat{P}_\omega(\cdot \mid z), \phi_\# P(\cdot \mid o))] \le \epsilon_{\mathrm{dyn}}$, and (iii) the action-flow velocity field satisfies $\mathbb{E}[\|u_\theta(a, \tau \mid h) - u^*(a, \tau \mid h)\|_2] \le \epsilon_{\mathrm{act}}$. By the Performance Difference Lemma~\citep{kakade2002approximately},
\begin{align}
    V^*(o_0) - V^{\pi_\theta}(o_0) &= \frac{1}{1-\gamma}\,\mathbb{E}_{o \sim d^{\pi_\theta}}\!\Big[V^*(o) \nonumber \\
    &\quad - \mathbb{E}_{a \sim \pi_\theta(\cdot \mid \phi(o), \hat{z}')}[Q^*(o, a)]\Big].
\end{align}
For each state $o$ with latent $z = \phi(o)$, denote by $\pi^*(z, z')$ the optimal policy conditioned on true next-step latent $z' \sim \phi_\# P(\cdot \mid o)$ and by $\tilde{\pi}_\theta(z, z')$ the learned flow policy given $z'$. Adding and subtracting $\mathbb{E}_{a \sim \pi^*(z, z')}[Q^*(o, a)]$ and $\mathbb{E}_{a \sim \tilde{\pi}_\theta(z, z')}[Q^*(o, a)]$ splits the single-step advantage gap into three terms:
\begin{enumerate}
    \item \emph{ASBM state-abstraction error:} Two observations mapped to the same latent $z$ satisfy $d_{\mathrm{ASB}}(o_i, o_j) \le \epsilon_{\mathrm{bisim}}$, so by Step 2 and standard bisimulation aggregation bounds~\citep{ferns2004metrics}, the single-step value loss is at most $\frac{2\epsilon_{\mathrm{bisim}}}{1-\gamma}$.
    \item \emph{Lookahead dynamics error:} Because $Q^*(o, \cdot)$ is $L_Q$-Lipschitz in $a$ and $\pi_\theta(\cdot \mid z, \hat{z}')$ is $L_\pi$-Lipschitz in $W_1$ with respect to $\hat{z}'$ (Assumption~\ref{assump:regularity}), Kantorovich--Rubinstein duality yields
    \[
        \Big|\mathbb{E}_{\tilde{\pi}_\theta(z, z')}[Q^*(o,a)] - \mathbb{E}_{\pi_\theta(z, \hat{z}')}[Q^*(o,a)]\Big| \le L_Q L_\pi \epsilon_{\mathrm{dyn}}.
    \]
    \item \emph{Rectified-flow action ODE error:} For any shared initialization $a(0)$, let $a_\theta(\tau)$ and $a^*(\tau)$ solve $\frac{da}{d\tau} = u_\theta(a, \tau \mid h)$ and $\frac{da}{d\tau} = u^*(a, \tau \mid h)$ on $\tau \in [0, 1]$. Since $u_\theta$ is $L_u$-Lipschitz in $a$, Gr\"onwall's inequality gives
    \[
        \mathbb{E}\big[\|a_\theta(1) - a^*(1)\|_2\big] \le e^{L_u}\!\int_0^1 \mathbb{E}\big[\|u_\theta - u^*\|_2\big]\,d\tau \le e^{L_u}\epsilon_{\mathrm{act}},
    \]
    which contributes at most $L_Q e^{L_u} \epsilon_{\mathrm{act}}$ to the single-step $Q^*$ gap.
\end{enumerate}
Substituting all three bounds into the Performance Difference Lemma gives
\begin{equation}
    V^*(o_0) - V^{\pi_\theta}(o_0) \le \frac{2\epsilon_{\mathrm{bisim}}}{(1-\gamma)^2} + \frac{L_Q L_\pi \epsilon_{\mathrm{dyn}}}{1-\gamma} + \frac{L_Q e^{L_u} \epsilon_{\mathrm{act}}}{1-\gamma}.
\end{equation}
Because $d_{\mathrm{ASB}}$ annihilates exogenous variations (Step 1), none of $\epsilon_{\mathrm{bisim}}, \epsilon_{\mathrm{dyn}}, \epsilon_{\mathrm{act}}$ depends on $\dim(\mathcal{S}^{\mathrm{irr}})$ or $h(s^{\mathrm{irr}})$, completing the proof.
\end{proof}

\end{document}